\pdfoutput=1
\documentclass[10pt,twocolumn,letterpaper]{article}
\usepackage[T1]{fontenc}
\usepackage[pagenumbers]{cvpr}
\usepackage{amsmath,amssymb,bm}
\usepackage{graphicx,booktabs,multirow}
\usepackage{cuted}
\usepackage{tikz}
\usetikzlibrary{arrows.meta,positioning,calc}
\usepackage{colortbl,tabularx}
\definecolor{oursrow}{HTML}{FFF6D5}
\newcommand{\bestcell}[1]{\textbf{#1}}
\newcommand{\secondcell}[1]{\underline{#1}}
\newcommand{\ranklegend}{\bestcell{Best} and \secondcell{second-best} results}
\definecolor{cvprblue}{rgb}{0.21,0.49,0.74}
\usepackage[pagebackref,breaklinks,colorlinks,allcolors=cvprblue]{hyperref}
\newcommand{\method}{TES-Attn}
\newcommand{\E}{\mathbb{E}}
\newcommand{\R}{\mathbb{R}}

\DeclareMathOperator{\Top}{Top}
\DeclareMathOperator{\softmax}{softmax}

\newcommand{\FewFourSpeedup}{1.45}
\newcommand{\FewFourRelativeSpeedup}{1.23}
\newcommand{\FewFourCDGain}{23.6}

\def\confName{CVPR}
\def\confYear{2027}
\title{TES-Attn: Sparse Attention via\\Spatial Tessellation and Moment Matching}
\author{%
  Hanxiao Sun$^{1,2}$\hspace{.65em}%
  Mingxin Yang$^{2}$\hspace{.65em}%
  Zebin He$^{1,2}$\hspace{.65em}%
  Xintong Han$^{2}$\hspace{.65em}%
  Chunchao Guo$^{2,\dagger}$\hspace{.65em}%
  Wenhan Luo$^{1,\dagger}$\\[4pt]
  {\normalsize $^{1}$The Hong Kong University of Science and Technology\qquad
  $^{2}$Tencent Hunyuan}%
}
\hypersetup{%
  pdftitle={TES-Attn: Sparse Attention via Spatial Tessellation and Moment Matching},
  pdfauthor={Hanxiao Sun, Mingxin Yang, Zebin He, Xintong Han, Chunchao Guo, Wenhan Luo}%
}

\newcommand{\authornotes}{%
  \begingroup
  \renewcommand{\thefootnote}{\ensuremath{\dagger}}%
  \footnotetext{Corresponding authors.}%
  \renewcommand{\thefootnote}{}%
  \footnotetext{Work done during an internship at Tencent Hunyuan.}%
  \endgroup
}

\makeatletter
\patchcmd{\@maketitle}{\vskip .375in}{\vskip .125in}{}{}
\patchcmd{\@maketitle}{\vspace*{24pt}}{\vspace*{17pt}}{}{}
\patchcmd{\@maketitle}{\vspace*{12pt}}{\vspace*{4pt}}{}{}
\makeatother
\begin{document}
\maketitle
\begin{strip}
\centering
\includegraphics[width=\linewidth]{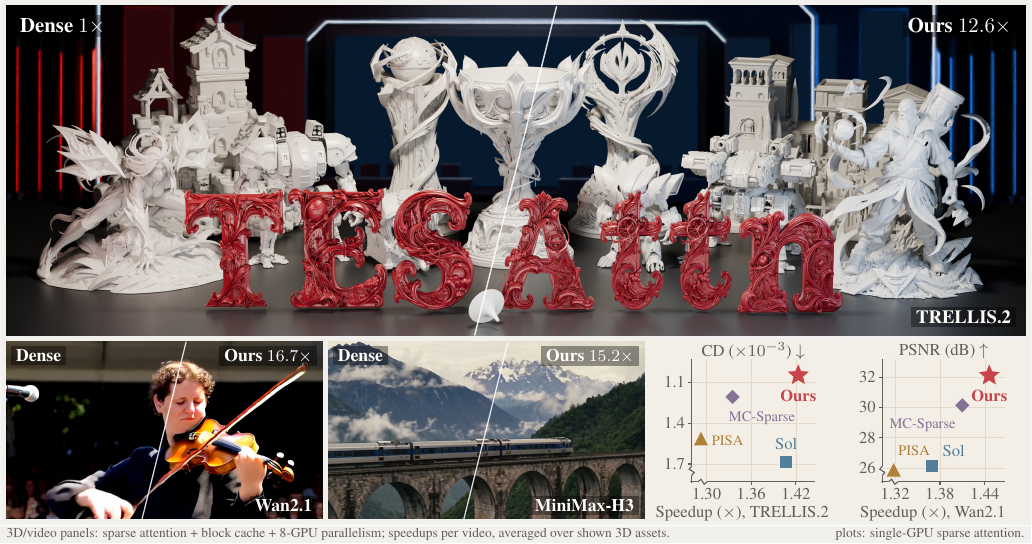}
\captionsetup{hypcap=false}
\captionof{figure}{\textbf{Quality and efficiency of TES-Attn.} Top: generated 3D assets. Bottom: generated video frames and fidelity--speed comparisons. TES-Attn accelerates 3D and video generation while preserving visual quality.}
\label{fig:teaser}
\captionsetup{hypcap=true}
\end{strip}

\authornotes
\begin{abstract}
Diffusion transformers enable detailed 3D and video generation, but long token sequences make dense attention a major inference bottleneck. Training-free sparse attention reduces computation by retaining selected interactions, yet existing methods face a tradeoff between selection cost and granularity, while coarse approximations of discarded tokens lose query-dependent value responses. We introduce \method{}, a training-free sparse attention framework that combines spatial token tessellation with joint key--value (KV) moment matching. Spatial tessellation organizes queries and keys into local groups and cells, enabling inexpensive global candidate retrieval followed by fine-grained token selection. For unselected tokens, joint K--V moment matching constructs two paired nodes per cell that capture key variation and its associated value variation, recovering a nonlinear, query-dependent response. Selected tokens and paired nodes share a single softmax, combining exact interactions with compact approximations of the remaining contributions. To reduce search cost, we reuse selected KV indices across denoising steps while recomputing attention weights and paired nodes from current features. Across the evaluated 3D and video generation settings, \method{} improves fidelity and reduces denoising latency relative to the compared sparse attention methods, achieving up to $1.61\times$ speedup over dense attention. Integrating block caching increases denoising speedup to $3.31\times$ on the same hardware, while eight-GPU parallel execution reaches up to $17.82\times$ relative to single-GPU dense inference.
\end{abstract}

\section{Introduction}
\label{sec:intro}
Both 3D and video generation widely adopt diffusion transformers (DiTs)~\cite{hy3d25,lattice,trellis2,roar3d,materialmvp,materialmvpplus,tango3d,wan,hunyuanvideo,ltxvideo}. Detailed outputs require long token sequences, and the quadratic cost of dense attention makes these sequences expensive to process across many layers and denoising steps. Training-free sparse attention reduces this cost by evaluating fewer interactions exactly, with the central challenge of preserving fidelity to the original model's output.

Two challenges remain in selecting and approximating attention interactions. First, selection must balance cost and granularity: blockwise methods select keys with different relevance as a single unit~\cite{svg2,pisa,sol}, while the concurrent work MC-Sparse~\cite{mcsparse} selects individual key--value (KV) tokens but computes dense attention probabilities whenever selection is refreshed. Second, compact approximations must preserve the contribution of unselected tokens. Mean KV representations~\cite{sol,svgear} lose the correspondence between a query's preference for different keys and their associated values. Global moment corrections~\cite{pisa} introduce query-dependent variation but share one K--V statistic across blocks, limiting their ability to capture local differences.

We present \method{}, a training-free sparse attention framework based on \emph{spatial token tessellation and joint K--V moment matching}. Nearby queries often attend to overlapping regions~\cite{dsv}, allowing spatial query groups to share KV selections. Spatial KV cell summaries guide inexpensive global candidate retrieval, followed by individual query--key comparisons that refine the selection. To represent unselected tokens, we use the observation that a cell's value response depends on how its keys and values vary together. Two paired KV nodes per cell encode this joint variation, recovering a nonlinear, query-dependent response beyond the cell mean. Selected tokens and paired nodes share a single softmax, combining precise individual interactions with compact approximations of the remaining contributions.

Across the evaluated 3D and video generation settings, \method{} improves fidelity and reduces denoising latency relative to the compared sparse baselines, reaching up to $1.61\times$ speedup over dense attention. Combining it with block caching yields up to $3.31\times$ denoising speedup on the same hardware; eight-GPU execution reaches up to $17.82\times$ relative to single-GPU dense inference. Our contributions are:

\begin{enumerate}
    \item \textbf{Spatial token tessellation for KV selection.}
    We introduce a coarse-to-fine selection strategy that uses spatial structure to reduce search cost while retaining the precision of individual KV selection.

    \item \textbf{Joint K--V moment matching.}
    We derive a two-node cell representation that captures joint key--value variation and preserves a nonlinear, query-dependent value response.

    \item \textbf{Evaluation across 3D and video generation.}
    We validate gains in speed and fidelity across both tasks and demonstrate compatibility with block caching and parallel execution.
\end{enumerate}

\section{Related Work}
\label{sec:related}
\paragraph{Sparse attention.}
Sparse attention reduces computation by selecting a subset of query--key interactions. Sparse VideoGen~\cite{svg} distinguishes spatial and temporal attention heads; Sliding Tile Attention~\cite{sta} uses spatiotemporal windows aligned with GPU tiles. Adaptive methods instead estimate which blocks matter for the current input. XAttention~\cite{xattention} uses antidiagonal samples, and SpargeAttention~\cite{sparge} combines attention-map prediction with online softmax filtering. Sparse VideoGen2~\cite{svg2} clusters and permutes tokens by feature similarity. PISA~\cite{pisa} uses covariance-aware block scores, while Sol-Attn~\cite{sol} selects blocks from pooled attention estimates. VSA~\cite{vsa} and VMoBA~\cite{vmoba} also support sparse attention during model training. MC-Sparse~\cite{mcsparse} forms balanced query groups and selects individual KV tokens using dense attention probabilities at anchor steps. Our spatial token tessellation supports a shared global search whose final decisions are made for individual keys.

\paragraph{Attention approximation.}
Linear attention replaces the softmax kernel with feature maps that admit efficient aggregation~\cite{linearattn,based}. SANA~\cite{sana}, SANA-Video~\cite{sanavideo}, and LinFusion~\cite{linfusion} develop this approach for visual generation, while SLA~\cite{sla} combines sparse and linear attention through fine-tuning. Training-free methods instead approximate unselected interactions within the pretrained attention operator. PISA~\cite{pisa} combines block means with a global first-order correction. Sol-Attn~\cite{sol} reuses pooled scores within the same online softmax. SVG-EAR~\cite{svgear} couples centroid-based compensation with error-aware routing. In language modeling, MuSe~\cite{muse} combines semantic cluster summaries with exact retrieval and studies covariance-based corrections. More broadly, sigma-point methods~\cite{julier2004} match moments when propagating distributions through nonlinear transformations. Our paired KV nodes preserve joint directional moments within each cell, giving a compact, query-dependent value response.

\paragraph{Temporal reuse.}
Feature caching exploits similarity between successive denoising steps. FORA~\cite{fora} reuses intermediate attention and MLP outputs. TeaCache~\cite{teacache} and EasyCache~\cite{easycache} adapt reuse decisions to estimated feature changes, while TaylorSeer~\cite{taylorseer} predicts future features from their temporal derivatives. DiTFastAttn~\cite{ditfastattn} shares attention across timesteps, and AdaSpa~\cite{adaspa} exploits stable sparse patterns and log-normalizers. MC-Sparse~\cite{mcsparse} caches query groups, selected KV indices, and dense-minus-sparse residuals. Sol-Engine~\cite{solengine,sol} combines sparse attention with diffusion-step caching and kernel optimizations. We study how block caching complements the spatial selection and current-feature approximation in \method{} to extend denoising acceleration.

\section{Method}
\label{sec:method}
\begin{figure*}[t]
\centering
\input{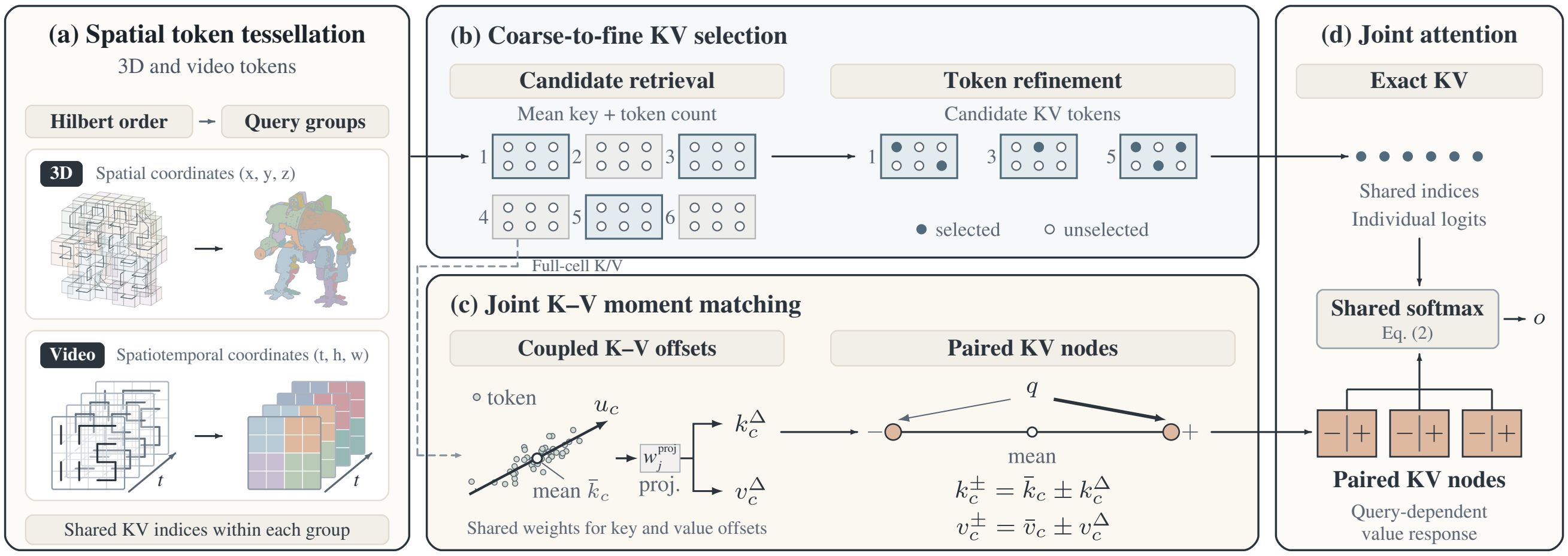}
\caption{\textbf{Overview of TES-Attn.}
\textbf{Left:} spatial token tessellation forms query groups for 3D and video inputs.
\textbf{Right:} candidate retrieval and token refinement select individual KV tokens. Paired nodes use full-cell statistics to preserve the tail's query-dependent value response. Joint attention combines both contributions under a shared softmax normalization. The grid and group size are simplified for illustration.}
\label{fig:method}
\end{figure*}

In this section, we present \method{}, a sparse attention framework that combines spatial token tessellation with joint K--V moment matching. Spatial tessellation guides the selection of important individual KV tokens through a reduced candidate set (Sec.~\ref{sec:routing}). Paired KV nodes preserve a query-dependent value response for the remaining tokens (Sec.~\ref{sec:moments}). Temporal reuse and block caching further reduce computation across denoising steps (Sec.~\ref{sec:execution}). Figure~\ref{fig:method} gives an overview.

\paragraph{Notation.}
For one attention head, let $Q,K,V\in\R^{N\times d}$ denote the query, key, and value matrices, with token vectors $q_i,k_j,v_j\in\R^d$ and scores $s_{ij}=q_i^\top k_j$. We omit the scaling factor $1/\sqrt d$ for brevity. Dense attention~\cite{transformer} computes
\begin{equation}
 \begin{aligned}
 O&=\softmax(QK^\top)V,\\
 o_i&=\frac{\sum_j e^{s_{ij}}v_j}{\sum_j e^{s_{ij}}}.
 \end{aligned}
 \label{eq:dense}
\end{equation}
Softmax acts row-wise, and queries and keys include positional encoding. We omit layer, head, and denoising-step indices unless needed.

\paragraph{Joint attention.}
We combine exact contributions from selected KV tokens and approximate cell contributions under a shared softmax normalization. For a query $i$ in group $G_g$, let $S_g$ contain the selected token indices and $\mathcal C_c$ denote a KV cell. We approximate the weighted value sum (numerator) and weight sum (denominator) over $\mathcal C_c\setminus S_g$ by $\widehat N_{ic}$ and $\widehat D_{ic}$, respectively, giving
\begin{equation}
 \widehat o_i=
 \frac{\underbrace{\sum_{j\in S_g}e^{s_{ij}}v_j}_{\text{Exact}}
       +\underbrace{\sum_c\widehat N_{ic}}_{\text{Approx.}}}
 {\underbrace{\sum_{j\in S_g}e^{s_{ij}}}_{\text{Exact}}
       +\underbrace{\sum_c\widehat D_{ic}}_{\text{Approx.}}}.
 \label{eq:combined}
\end{equation}
Sec.~\ref{sec:routing} selects $S_g$, and Sec.~\ref{sec:moments} constructs the cell representation used for the approximate contributions.

\subsection{Spatial token tessellation for KV selection}
\label{sec:routing}
Methods based on pooled scores or block statistics select entire KV blocks~\cite{pisa,sol}. This reduces selection cost, but a block can contain both highly relevant and weakly relevant keys. Selecting individual tokens from dense attention probabilities resolves this distinction, at the cost of evaluating every query--key pair when the selection is refreshed~\cite{mcsparse}. We observe that coarse estimates can identify a candidate set containing most of the attention mass even when they cannot reliably rank the individual keys within it. This makes a coarse-to-fine strategy effective: inexpensive \emph{candidate retrieval} locates promising keys across the full input, and \emph{token refinement} resolves their individual relevance.

\paragraph{Spatial token tessellation.}
Nearby queries often attend to overlapping keys~\cite{dsv}, making spatial neighborhoods a natural unit for shared KV selection. Sequence order need not preserve these neighborhoods, especially for sparse 3D inputs. We therefore tessellate the token set into spatially coherent groups. A Hilbert traversal provides an order that preserves spatial locality, allowing us to form fixed-size groups even for unevenly occupied 3D inputs. Specifically, we compute Hilbert indices from the spatial $(x,y,z)$ or spatiotemporal $(t,h,w)$ coordinates used by 3D rotary position embeddings~\cite{trellis2,wan}, then partition the resulting order into \emph{query groups} $G_g$ and smaller \emph{KV cells} $\mathcal C_c$. Query groups share a selected KV index set, while KV cells summarize keys and values for retrieval and approximation. Every query group can select keys from the full input.

\paragraph{Candidate retrieval.}
We summarize each KV cell by its mean key $\bar{k}_c=\E_c[k]$ and token count $n_c=|\mathcal C_c|$, where $\E_c$ denotes the uniform cell average. Each query scores these summaries independently, preserving its preferences within the group. Normalizing before aggregation gives the estimated attention mass of cell $c$ for query group $g$:
\begin{equation}
 M_{gc}=\sum_{i\in G_g}\operatorname{softmax}_{c}\!\left(q_i^\top \bar{k}_c+\log n_c\right).
 \label{eq:coarsemass}
\end{equation}
The count term accounts for the number of keys represented by each summary. We distribute $M_{gc}$ among the cell's tokens to rank candidates and retain $B'\geq B$ of them, where $B=\operatorname{round}(\rho N)$ is the final selection size at exact-token density $\rho$. This larger candidate set leaves room for refinement to recover relevant keys that a coarse ranking alone would discard. Attention from a preceding resolution stage can additionally guide retrieval when available. Further selection details are provided in the supplementary material.

\paragraph{Token refinement.}
Within this candidate set, we compare each key with the individual queries in $G_g$ and aggregate their normalized scores:
\begin{equation}
 \begin{aligned}
 m_{gj}&=\sum_{i\in G_g}\exp(s_{ij}-\widehat\ell_i),\\
 S_g&=\Top_B\{m_{gj}:j\text{ is a candidate}\}.
 \end{aligned}
 \label{eq:refine}
\end{equation}
Here $\Top_B$ returns the $B$ highest-scoring token indices, and $\widehat\ell_i=\log\sum_c n_c e^{q_i^\top \bar{k}_c}$ is the log-normalizer already computed during retrieval. Reusing it lets $m_{gj}$ estimate each key's total attention mass across the group without a full query--key evaluation. The resulting $S_g$ retains keys independently of their cell neighbors; queries share these indices while computing their own attention weights.

\subsection{Joint K--V moment matching}
\label{sec:moments}
We now construct the cell representation for the approximate branch in Eq.~\ref{eq:combined}.
The representation should preserve both how much attention a cell receives and which value it returns as the query changes.

\paragraph{Query-dependent value response.}
Mean KV compensation~\cite{sol,svgear} lets a query change a cell's attention mass, but its value response remains the same mean. To characterize the missing response, consider a query $q$ attending only to the tokens in $\mathcal C_c$. Its exact attention output is
\begin{equation}
 f_c(q)=\frac{\E_c[e^{q^\top k}v]}{\E_c[e^{q^\top k}]}
       =\frac{N_c(q)}{D_c(q)}.
 \label{eq:cell-response}
\end{equation}
Here $N_c(q)$ and $D_c(q)$ are the exact weighted value sum and weight sum over the full cell. Thus $N_c(q)=D_c(q)f_c(q)$: the cell's numerator contribution equals its total unnormalized weight times its normalized value response. At $q=0$, all tokens receive equal weight and $f_c(0)=\bar v_c=\E_c[v]$, so mean compensation is exact there.

Following PISA's mean-centered first-order analysis~\cite{pisa}, write $\delta k_j=k_j-\bar k_c$ and $\delta v_j=v_j-\bar v_c$. The common factor $e^{q^\top\bar k_c}$ cancels in Eq.~\ref{eq:cell-response}. Expanding the remaining exponential about $q^\top\delta k=0$ yields no linear correction in the centered denominator because $\E_c[\delta k]=0$. The cell response is therefore
\begin{equation}
 f_c(q)=\bar v_c+\Sigma_c^{vk}q+\mathcal O(\|q\|^2),
 \qquad q\to0,
 \label{eq:cell-linear}
\end{equation}
where $\Sigma_c^{vk}=\E_c[\delta v\,\delta k^\top]$ is the cell's K--V covariance. At $q=0$, it is exactly the derivative of the cell's attention output with respect to the query. It describes how the returned value changes as the query favors different keys. PISA reduces cost by sharing a global correction across blocks, limiting its ability to capture differences between cells. Keeping a separate $d\times d$ matrix for every cell would retain these local relations but increase storage and computation. We instead seek a compact representation of each cell's own response.

\paragraph{Paired KV representation.}
We represent each cell by two equally weighted KV nodes:
\begin{equation}
 k_c^\pm=\bar{k}_c\pm k_c^\Delta,\qquad
 v_c^\pm=\bar{v}_c\pm v_c^\Delta,
 \label{eq:nodes}
\end{equation}
where $k_c^\Delta$ and $v_c^\Delta$ are cell offsets to be determined. Their symmetric placement preserves both means. We choose the offsets to retain key spread, which affects the cell's attention mass, and the associated value variation that drives Eq.~\ref{eq:cell-linear}.

With two nodes, we target these statistics along one representative direction $u_c$. We choose the direction of greatest key variation, since query changes along it most strongly separate scores within the cell. Starting from a unit vector, we estimate $u_c$ with a few power iterations:
\begin{equation}
 u_c\leftarrow
 \frac{\E_c[\delta k(\delta k^\top u_c)]}
 {\|\E_c[\delta k(\delta k^\top u_c)]\|_2}.
 \label{eq:power}
\end{equation}
Each update pools centered keys in proportion to their projections onto the current direction, then normalizes the result. Repeating this operation emphasizes the direction of greatest key variation without forming a covariance matrix.

Each key's centered projection onto this direction gives a signed weight. We normalize by the projected standard deviation $\sigma_c$:
\begin{equation}
 \sigma_c^2=\E_c[(u_c^\top\delta k)^2],\qquad
 w_j^{\mathrm{proj}}=\frac{u_c^\top\delta k_j}{\sigma_c}.
 \label{eq:projected}
\end{equation}
The weights distinguish opposite sides of the key mean. We use the same weights to pool key and value deviations:
\begin{equation}
 k_c^\Delta=\E_c[\delta k\,w^{\mathrm{proj}}],\qquad
 v_c^\Delta=\E_c[\delta v\,w^{\mathrm{proj}}].
 \label{eq:joint}
\end{equation}
Sharing the weights makes the value offset follow the tokens that define the key offset; both offsets use only vector reductions. The pair retains the projected key variance, $(u_c^\top k_c^\Delta)^2=\sigma_c^2$. Its K--V covariance satisfies $v_c^\Delta(k_c^\Delta)^\top u_c=\Sigma_c^{vk}u_c$, matching the first-order response in Eq.~\ref{eq:cell-linear} along $u_c$. Matching these directional second moments together with both cell means is our \emph{joint K--V moment matching}. The identities hold for the estimated direction; derivations are provided in the supplementary material. Cells with zero projected variance use zero offsets, recovering mean KV compensation.

Evaluating the cell response in Eq.~\ref{eq:cell-response} on these two nodes gives
\begin{equation}
 \begin{aligned}
 \widehat f_c(q)
 &=\frac{e^{q^\top k_c^+}v_c^+ + e^{q^\top k_c^-}v_c^-}
 {e^{q^\top k_c^+}+e^{q^\top k_c^-}}\\
 &=\bar v_c+v_c^\Delta\tanh(q^\top k_c^\Delta).
 \end{aligned}
 \label{eq:response}
\end{equation}
The response interpolates between $v_c^-$ and $v_c^+$ according to the query's key preference, returning $\bar v_c$ under equal weights.

\paragraph{From cell responses to attention.}
To obtain $\widehat N_{ic}$ and $\widehat D_{ic}$ for joint attention (Eq.~\ref{eq:combined}), we weight the paired nodes by the number of tokens left unselected in each cell. For query group $g$, this count is
\begin{equation}
 r_{gc}=n_c-|S_g\cap\mathcal C_c|.
 \label{eq:remaining}
\end{equation}
Each paired node represents $r_{gc}/2$ remaining tokens, giving the approximate contributions
\begin{equation}
 \begin{aligned}
 \widehat D_{ic}&=\frac{r_{gc}}{2}\sum_{\nu\in\{+,-\}}e^{q_i^\top k_c^\nu},\\
 \widehat N_{ic}&=\frac{r_{gc}}{2}\sum_{\nu\in\{+,-\}}e^{q_i^\top k_c^\nu}v_c^\nu.
 \end{aligned}
 \label{eq:node-contributions}
\end{equation}
These satisfy $\widehat N_{ic}=\widehat D_{ic}\widehat f_c(q_i)$, connecting the cell response to the global attention output. The multiplicity enters as a logit bias $\log(r_{gc}/2)$; joint attention then combines selected tokens and paired nodes in a single online softmax~\cite{flashattention}. Cells with $r_{gc}=0$ are omitted. The selection normalizer $\widehat\ell_i$ does not enter this output calculation.

We fit the paired nodes to each full cell at every executed attention call and share them across query groups; only the remaining count $r_{gc}$ changes with $S_g$. This keeps moment computation linear in the number of tokens. Further analysis is provided in the supplementary material.

\subsection{Temporal reuse and block caching}
\label{sec:execution}
We further reduce denoising cost by reusing KV selections and block residuals across steps.

\paragraph{Temporal reuse.}
Attention patterns often remain similar across nearby denoising steps~\cite{mcsparse}. We therefore reuse $S_g$ between periodic refreshes, while computing attention weights and paired KV nodes from current features. This amortizes candidate retrieval and token refinement while allowing the attention output to adapt to the evolving denoising state.

\paragraph{Composition with block caching.}
Sparse attention reduces the cost of evaluating a block, and block caching reduces how often that evaluation is needed. We compose the two by reusing slowly varying block residuals across denoising steps~\cite{fora,teacache}. Let $F_t$ denote a transformer block or block stack, including residual connections. At a recomputed step $s$, we evaluate $F_s$ using \method{} and cache $R_s=F_s(X_s)-X_s$; a reused step returns $X_t+R_s$. Retaining the current input lets the native sampler continue to update its state at every step.

\section{Experiments}
\label{sec:exp}

\subsection{Experimental Setup}
\label{sec:protocol}
\paragraph{Models and baselines.}
For 3D generation, we evaluate \method{} on TRELLIS.2~\cite{trellis2}; for video generation, we use Wan2.1-1.3B~\cite{wan} and MiniMax-H3~\cite{minimaxh3}. We compare with Sol-Attn~\cite{sol}, PISA~\cite{pisa}, and MC-Sparse~\cite{mcsparse}.

\paragraph{Metrics.}
For TRELLIS.2, we use 50 collected images with rich geometric detail and report Chamfer distance (CD), 95th-percentile Hausdorff distance (HD95), F1, and IoU. For video generation, we randomly sample a pool of 50 prompts enhanced by the VBench team~\cite{vbench}, and measure PSNR, SSIM~\cite{ssim}, and LPIPS~\cite{lpips}. All fidelity metrics compare against dense generation with the same input and seed. We report denoising time and speedup over dense attention; unless stated otherwise, timing uses one H20 GPU. Further details are provided in the supplementary material.

\subsection{Comparison with Existing Methods}
\label{sec:comparison}
\begin{table}[t]
\caption{Comparison of geometric quality and generation speed on TRELLIS.2. CD and HD95 are reported in units of $10^{-3}$.}
\label{tab:main}
\centering
\small
\setlength{\tabcolsep}{1pt}
\begin{tabular*}{\columnwidth}{@{\extracolsep{\fill}}lcccccc@{}}
\toprule
Method & Time (s) & Speedup & CD $\downarrow$ & HD95 $\downarrow$ & F1 (\%) $\uparrow$ & IoU (\%) $\uparrow$ \\
\midrule
Dense & 25.875 & 1.000$\times$ & -- & -- & -- & -- \\
Sol & \secondcell{18.392} & \secondcell{1.407$\times$} & 1.688 & 3.812 & 97.61 & 66.11 \\
PISA & 20.019 & 1.292$\times$ & 1.517 & 3.488 & 97.98 & 67.66 \\
MC-Sparse & 19.383 & 1.335$\times$ & 1.209 & 2.342 & 98.99 & 79.70 \\
\rowcolor{oursrow}
Ours (10\%) & \bestcell{18.182} & \bestcell{1.423$\times$} & \secondcell{1.050} & \secondcell{2.091} & \secondcell{99.04} & \secondcell{82.15} \\
\rowcolor{oursrow}
Ours (15\%) & 19.364 & 1.336$\times$ & \bestcell{0.861} & \bestcell{1.729} & \bestcell{99.32} & \bestcell{85.28} \\
\bottomrule
\end{tabular*}
\end{table}

\paragraph{3D generation.}
On TRELLIS.2, \method{} achieves $1.423\times$ denoising speedup at 10\% exact KV density while outperforming the sparse baselines on all four fidelity metrics (Table~\ref{tab:main}). Increasing the density to 15\% reduces CD from $1.050$ to $0.861$ and raises IoU from $82.15\%$ to $85.28\%$. Its denoising time of $19.364$\,s remains comparable to MC-Sparse's $19.383$\,s.

\begin{table}[t]
\caption{Comparison of video quality and generation speed on Wan2.1-1.3B and MiniMax-H3. Denoising uses one H20 GPU for Wan and seven for H3, with communication included.}
\label{tab:video-comparison}
\label{tab:video}
\label{tab:minimax-h3-vbench6}
\centering
\small
\setlength{\tabcolsep}{2pt}
\renewcommand{\arraystretch}{1.08}
\begin{tabularx}{\columnwidth}{l*{5}{>{\centering\arraybackslash}X}}
\toprule
Method & Time (s) & Speedup & PSNR $\uparrow$ & SSIM $\uparrow$ & LPIPS $\downarrow$ \\
\midrule
\multicolumn{6}{c}{\textbf{Wan2.1-1.3B}} \\
\midrule
Dense & 234.192 & 1.000$\times$ & -- & -- & -- \\
Sol & 171.074 & 1.369$\times$ & 26.160 & 0.8786 & 0.0815 \\
PISA & 177.661 & 1.318$\times$ & 25.862 & 0.8713 & 0.0882 \\
MC-Sparse & \secondcell{166.116} & \secondcell{1.410$\times$} & \secondcell{30.140} & \secondcell{0.9323} & \secondcell{0.0439} \\
\rowcolor{oursrow}
Ours & \bestcell{161.986} & \bestcell{1.446$\times$} & \bestcell{32.101} & \bestcell{0.9517} & \bestcell{0.0302} \\
\midrule
\multicolumn{6}{c}{\textbf{MiniMax-H3}} \\
\midrule
Dense & 1068.257 & 1.000$\times$ & -- & -- & -- \\
Sol & 759.419 & 1.407$\times$ & 22.445 & 0.7924 & 0.1125 \\
PISA & 764.891 & 1.397$\times$ & 22.218 & 0.7748 & 0.1230 \\
MC-Sparse & \secondcell{679.325} & \secondcell{1.573$\times$} & \secondcell{25.746} & \secondcell{0.8803} & \secondcell{0.0671} \\
\rowcolor{oursrow}
Ours & \bestcell{662.035} & \bestcell{1.614$\times$} & \bestcell{26.398} & \bestcell{0.8941} & \bestcell{0.0570} \\
\bottomrule
\end{tabularx}
\end{table}

\paragraph{Video generation.}
\label{sec:video}
Table~\ref{tab:video-comparison} shows that \method{} achieves the lowest denoising latency and best PSNR, SSIM, and LPIPS on both video models. Compared with MC-Sparse, the strongest baseline in these comparisons, it improves PSNR by $1.961$ and $0.652$\,dB while reducing denoising time by $2.49\%$ and $2.55\%$ on Wan2.1 and MiniMax-H3, respectively.

\begin{figure*}[t]
\centering
\includegraphics[width=\textwidth]{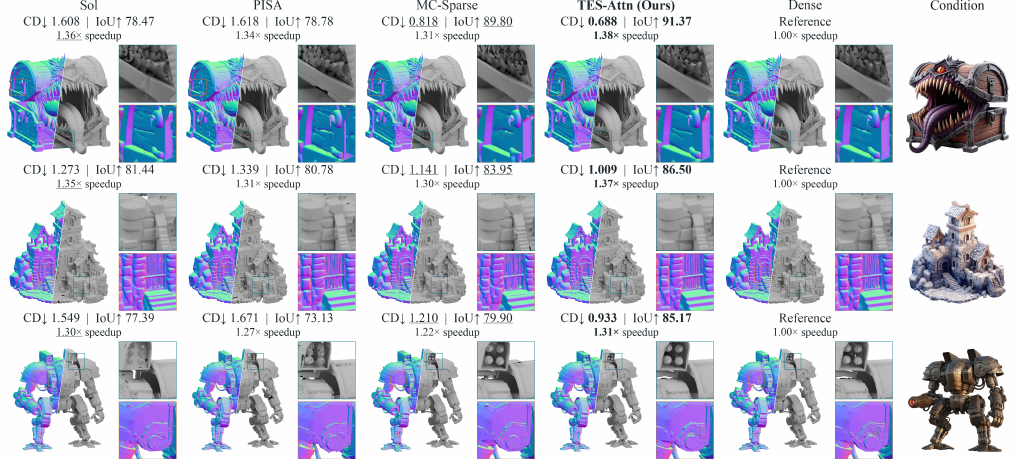}
\caption{\textbf{Qualitative comparison on TRELLIS.2.}
Selected examples combine normals (left), clay shading (right), and matched detail crops; conditioning images appear at right. Labels report CD ($\times10^{-3}$), IoU (\%), and denoising speedup. \bestcell{Bold} and \secondcell{underlining} mark best and second-best sparse results.}
\label{fig:qualitative3d}
\end{figure*}

\begin{figure*}[t]
\centering
\includegraphics[width=\textwidth]{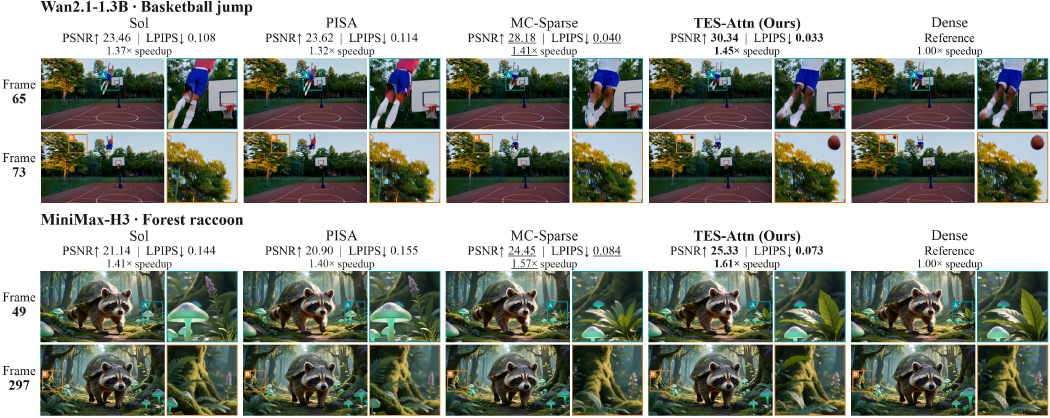}
\caption{\textbf{Qualitative comparison on Wan and MiniMax-H3.} Matched frames and enlarged details highlight basketball motion (top) and forest vegetation (bottom). Labels report full-video PSNR (dB), LPIPS, and denoising speedup. \bestcell{Bold} and \secondcell{underlining} mark best and second-best sparse results.}
\label{fig:qualitative-video}
\end{figure*}

\paragraph{Qualitative results.}
Figure~\ref{fig:qualitative3d} shows that \method{} preserves geometric structures and fine details more faithfully, while other methods exhibit more structural inconsistencies with the dense-attention references. The matched crops expose differences in local surface detail alongside the overall shapes. In the basketball and forest scenes (Figure~\ref{fig:qualitative-video}), \method{} preserves the basketball position, character poses, leaf shapes, and plant arrangement more consistently with the dense references across both displayed frames.

\subsection{Ablation Studies}
We conduct component ablations on a random subset of 3D objects using TRELLIS.2, whose sparse, irregular token layouts are well suited to evaluating spatial KV selection. All variants share the same exact KV budget and generation seed. We average geometric fidelity metrics over objects and latency over three timed runs per object.
\begin{table}[t]
\caption{\textbf{Spatial token tessellation for KV selection.} We ablate query grouping, candidate retrieval, and token refinement. Grouping variants change only the query partition. Metric definitions follow Table~\ref{tab:main}. \ranklegend.}
\label{tab:routing}
\centering
\small
\setlength{\tabcolsep}{2.15pt}
\resizebox{\columnwidth}{!}{
\begin{tabular}{@{}lrrrrr@{}}
\toprule
Variant & Speedup & CD $\downarrow$ & HD95 $\downarrow$ & F1 $\uparrow$ & IoU $\uparrow$ \\
\midrule
w/o spatial tessellation & & & & & \\
\quad Random & \secondcell{1.249$\times$} & 4.584 & 9.618 & 85.55 & 45.11 \\
\quad Contiguous (PISA/Sol) & 1.247$\times$ & 1.147 & 2.372 & 99.16 & 83.81 \\
\quad PDDP (MC-Sparse) & 1.193$\times$ & 1.954 & 4.047 & 97.28 & 72.76 \\
\addlinespace[2pt]
w/o candidate retrieval & 1.217$\times$ & \secondcell{0.873} & 2.000 & 99.45 & \secondcell{87.79} \\
w/o token refinement & \bestcell{1.307$\times$} & 1.413 & 2.940 & 98.44 & 79.14 \\
\midrule
TES-Attn (Morton) & 1.248$\times$ & 0.886 & \secondcell{1.817} & \secondcell{99.48} & 87.33 \\
\rowcolor{oursrow}
TES-Attn (Hilbert) & \secondcell{1.249$\times$} & \bestcell{0.859} & \bestcell{1.742} & \bestcell{99.49} & \bestcell{88.06} \\
\bottomrule
\end{tabular}}
\end{table}

\begin{table}[t]
\caption{\textbf{Joint K--V moment matching.} Comparison of tail approximations in geometric fidelity, attention accuracy, and denoising speedup. Relative attention RMSE uses fixed Q/K/V and selections. Linearization replaces $\tanh(t)$ by $t$ while retaining the paired-node normalizer. \ranklegend.}
\label{tab:moments}
\centering
\small
\setlength{\tabcolsep}{3pt}
\resizebox{\columnwidth}{!}{
\begin{tabular}{lrrrr}
\toprule
Variant & Speedup & CD $\downarrow$ & HD95 $\downarrow$ & Attn. RMSE $\downarrow$ \\
\midrule
Mean tail & \secondcell{1.307$\times$} & \secondcell{0.975} & \secondcell{1.865} & \secondcell{0.04857} \\
Key moments only & 1.246$\times$ & 1.041 & 2.003 & 0.05125 \\
No tail & \bestcell{1.343$\times$} & 1.688 & 3.460 & 0.09426 \\
Linearized tail response & 1.170$\times$ & 1.348 & 2.617 & 0.08304 \\
\midrule
\rowcolor{oursrow}
Joint K--V (TES-Attn) & 1.249$\times$ & \bestcell{0.859} & \bestcell{1.742} & \bestcell{0.03606} \\
\bottomrule
\end{tabular}}
\end{table}

\paragraph{Spatial token tessellation for KV selection.}
\label{sec:routing-ablation}
We first replace Hilbert query grouping with random groups, Morton order, contiguous sequence groups as in Sol-Attn and PISA~\cite{sol,pisa}, and the official PDDP grouping from MC-Sparse~\cite{mcsparse}, keeping the group size, selector, and tail approximation fixed. Table~\ref{tab:routing} shows that random grouping increases CD from $0.859$ to $4.584$, demonstrating the importance of spatial coherence. Morton remains close to Hilbert (CD $0.886$), though its traversal can jump across hierarchical cell boundaries and place spatially separated tokens in the same group. Contiguous grouping follows sequence order without enforcing spatial proximity and yields CD $1.147$. PDDP groups queries by feature similarity and gives CD $1.954$. Its larger error suggests that this grouping is less compatible with our cellwise tail compensation, as spatial neighbors can receive substantially different KV selections.

Candidate retrieval improves speedup from $1.217\times$ to $1.249\times$ while preserving geometric fidelity. Without token refinement, CD rises to $1.413$ and IoU drops from $88.06\%$ to $79.14\%$, showing that ranking individual tokens within retrieved cells is essential for accurate KV selection.

\begin{table*}[!t]
\caption{Denoising speed with cumulative application of TES-Attn, block caching (BC), and eight-GPU parallelism. Speedups are relative to single-GPU dense inference.}
\label{tab:extreme-composition}
\centering
\setlength{\tabcolsep}{3pt}
\small
\begin{minipage}[t]{0.322\textwidth}
\centering
\textbf{TRELLIS.2}\par\smallskip
\begin{tabular}{@{}lrrr@{}}
\toprule
Stage & GPUs & Time (s) & Speedup \\
\midrule
Dense & 1 & 70.02 & $1.00\times$ \\
+ TES-Attn & 1 & 47.94 & $1.46\times$ \\
+ BC & 1 & 21.17 & $3.31\times$ \\
+ Parallel & 8 & 4.98 & $14.05\times$ \\
\bottomrule
\end{tabular}
\end{minipage}\hfill
\begin{minipage}[t]{0.322\textwidth}
\centering
\textbf{Wan2.1-1.3B}\par\smallskip
\begin{tabular}{@{}lrrr@{}}
\toprule
Stage & GPUs & Time (s) & Speedup \\
\midrule
Dense & 1 & 234.86 & $1.00\times$ \\
+ TES-Attn & 1 & 161.45 & $1.45\times$ \\
+ BC & 1 & 95.78 & $2.45\times$ \\
+ Parallel & 8 & 13.18 & $17.82\times$ \\
\bottomrule
\end{tabular}
\end{minipage}\hfill
\begin{minipage}[t]{0.322\textwidth}
\centering
\textbf{MiniMax-H3}\par\smallskip
\begin{tabular}{@{}lrrr@{}}
\toprule
Stage & GPUs & Time (s) & Speedup \\
\midrule
Dense & 1 & 367.17 & $1.00\times$ \\
+ TES-Attn & 1 & 320.36 & $1.15\times$ \\
+ BC & 1 & 164.06 & $2.24\times$ \\
+ Parallel & 8 & 23.85 & $15.39\times$ \\
\bottomrule
\end{tabular}
\end{minipage}
\end{table*}

\paragraph{Joint K--V moment matching.}
\label{sec:moment-ablation}
We compare joint K--V moment matching with alternative tail approximations to evaluate the benefit of modeling key and value variations jointly. Table~\ref{tab:moments} reports denoising speedup, geometric fidelity, and relative attention RMSE. Compared with mean tails, joint matching reduces attention RMSE from $0.04857$ to $0.03606$ ($25.8\%$) and CD from $0.975$ to $0.859$ ($11.9\%$), with $4.6\%$ additional denoising time. Using key moments alone yields CD $1.041$ at a comparable speedup, highlighting the benefit of capturing the query-dependent value response. Removing the tail or linearizing its response increases CD to $1.688$ and $1.348$, respectively, further supporting the paired K--V representation of discarded tokens.

\subsection{Efficiency Analysis}
\label{sec:mechanism}
\begin{figure}[t]
\centering
\includegraphics[width=\linewidth,trim=0 10bp 0 0,clip]{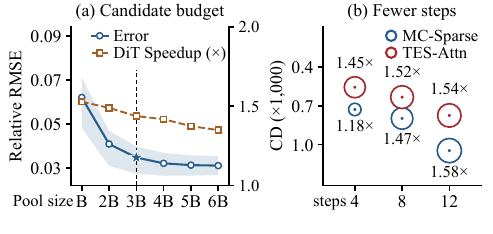}
\caption{\textbf{Selection efficiency and fewer denoising steps on five official TRELLIS.2 examples.} (a) Attention error (left axis; mean and range) and DiT denoising speedup (right axis) versus candidate size. The vertical dashed line marks $3B$. (b) Comparison at 10\% KV density. Higher points have lower CD; larger circles indicate faster inference. Labels give denoising speedups relative to Dense.}
\label{fig:mechanism}
\end{figure}

\paragraph{Selection quality and efficiency.}
We evaluate candidate retrieval on five official TRELLIS.2 examples with a fixed final KV budget of $B$. Figure~\ref{fig:mechanism}a compares attention error and denoising speedup as the candidate size increases from $B$ to $6B$. Expanding the candidates to $3B$ reduces mean attention error from $0.0620$ to $0.0347$. Further expansion to $6B$ provides only a modest reduction to $0.0310$, while lowering speedup from $1.44\times$ to $1.35\times$. The default $3B$ therefore balances selection quality and search cost.

\paragraph{Efficiency with fewer steps.}
We evaluate few-step inference on five official TRELLIS.2 examples without additional training, using the same 10\% KV density for both methods. Figure~\ref{fig:mechanism}b compares \method{} with the concurrent work MC-Sparse~\cite{mcsparse} at 4, 8, and 12 steps. All methods use uniformly spaced time points transformed by TRELLIS.2's original nonlinear time rescaling. \method{} achieves lower CD at all three step counts and faster inference at four and eight steps. At four steps, it is $\FewFourRelativeSpeedup\times$ faster than MC-Sparse while reducing mean CD by $\FewFourCDGain\%$, reaching $\FewFourSpeedup\times$ speedup over dense attention. These results highlight the benefit of reducing selection overhead when fewer steps are available to amortize it.

\subsection{Block Caching and Parallel Acceleration}
We evaluate \method{} combined with whole-block caching and eight-GPU parallel inference on TRELLIS.2, Wan2.1-1.3B, and MiniMax-H3, retaining all sampling steps. Table~\ref{tab:extreme-composition} reports denoising time and cumulative speedup as each optimization is added. With block caching, \method{} achieves $2.24\times$--$3.31\times$ speedup on one GPU. Eight-GPU execution further increases speedup to $14.05\times$, $17.82\times$, and $15.39\times$ on the three models, respectively, relative to single-GPU dense inference. Both parallel video outputs remain bit-identical to their single-GPU cached counterparts. These results demonstrate that \method{} combines effectively with block caching and parallel execution for further acceleration.

\section{Conclusion}
\label{sec:conclusion}
We presented \method{}, a training-free sparse attention framework based on spatial token tessellation and joint K--V moment matching. Spatial tessellation makes shared global selection efficient while preserving the ability to choose individual KV tokens. Joint moment matching represents how the remaining tokens respond to each query through two paired KV nodes per cell. Together, these designs improve the speed--quality tradeoff on 3D and video DiTs. Component studies connect the gains to spatially coherent selection and query-dependent value responses, while block caching and parallel execution extend the acceleration across all three evaluated backbones.

The central insight is that compact spatial structure can support both the discovery and representation of important interactions. Cell summaries organize the search, individual comparisons resolve relevant keys, and joint moments preserve the changing value response of the remainder.

\paragraph{Limitations and future work.}
On long denoising schedules, methods using dense anchors can amortize their overhead across many steps, limiting our relative speed advantage. Future work will explore fine-tuning to support greater sparsity and distillation to reduce denoising steps. Together, these directions could reduce both the attention cost within each denoising step and the number of model evaluations required for generation.

\clearpage
{\small
\bibliographystyle{ieeenat_fullname}
\bibliography{main}
}

\clearpage
\appendix
\numberwithin{equation}{section}
\setcounter{table}{0}
\renewcommand{\thetable}{S\arabic{table}}
\renewcommand{\theHtable}{supp.\arabic{table}}
\setcounter{figure}{0}
\renewcommand{\thefigure}{S\arabic{figure}}
\renewcommand{\theHfigure}{supp.\arabic{figure}}
\maketitlesupplementary

\begin{strip}
\centering
\includegraphics[width=\linewidth]{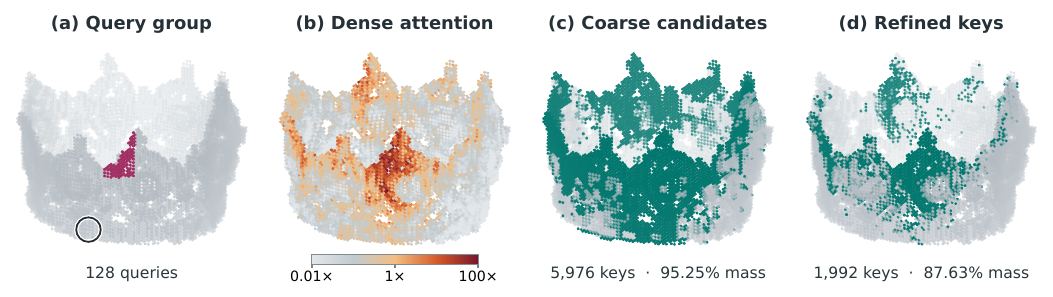}
\captionsetup{hypcap=false}
\captionof{figure}{\textbf{Where a query group attends on a TRELLIS.2 crown.}
(a) The 128 query tokens appear in magenta. The circle locates the cell in
Fig.~\ref{fig:sup-cell-response}. (b) Color shows the group's mean dense
attention probability per key relative to the uniform probability $1/N$.
The color scale spans $0.01$ to $100$ times uniform.
(c,d) Teal marks the $3B$ coarse candidates and the $B$ refined keys in
the same view. Percentages give their shares of total dense attention.}
\label{fig:sup-spatial-selection}
\captionsetup{hypcap=true}
\end{strip}

\section{Candidate retrieval and token refinement}
\label{sec:sup-selection}

In each head, $G_g$ groups consecutive queries in Hilbert order, $c(j)$
is the KV cell containing key $j$, and $n_c$ is its token count.
We absorb $1/\sqrt d$ into each query $q_i$.

\paragraph{Candidate retrieval.}
Scoring each nonempty cell by its mean key $\bar k_c$ gives the
log-normalizer and the cell's attention mass for query group $g$,
\begin{equation}
\begin{aligned}
  \widehat\ell_i &= \log\sum_c n_c\exp(q_i^\top\bar k_c),\\
  M_{gc} &= n_c\sum_{i\in G_g}\exp(q_i^\top\bar k_c-\widehat\ell_i).
\end{aligned}
\label{eq:sup-cell-mass}
\end{equation}
We distribute $M_{gc}$ equally among the cell's keys and, when available,
add the low-resolution attention prior $P_{gj}$ using
\begin{equation}
 h_{gj}=(1-\lambda)\frac{M_{g,c(j)}}{n_{c(j)}}+\lambda P_{gj}.
\label{eq:sup-candidate}
\end{equation}
The $B'$ highest-scoring keys form the candidate set $\mathcal A_g$.

\paragraph{Token refinement.}
We score each candidate using its own key and retain the top
$B=\operatorname{round}(\rho N)$ of $N$ eligible keys,
\begin{equation}
\begin{aligned}
 m_{gj}&=\sum_{i\in G_g}\exp(q_i^\top k_j-\widehat\ell_i),
                \qquad j\in\mathcal A_g,\\
 S_g&=\Top_B\{m_{gj}:j\in\mathcal A_g\}.
\end{aligned}
\label{eq:sup-refinement}
\end{equation}
\paragraph{Low-resolution attention prior.}
TRELLIS.2 supplies the corresponding layer's Q/K features from the final
positive-conditioning step of its dense shape-512 stage. Let $A_{uv}$
denote the resulting low-resolution attention probabilities and $p(j)$ the
parent of high-resolution token $j$. When the corresponding coarse grid
position is empty, we use the nearest occupied parent. Splitting a parent's
attention mass evenly among its $d_v$ high-resolution children gives
\begin{equation}
\begin{aligned}
 d_v&=\big|\{j:p(j)=v\}\big|,\\
 P_{gj}&=\frac{1}{d_{p(j)}}\sum_{i\in G_g}A_{p(i),p(j)}.
\end{aligned}
\label{eq:sup-prior}
\end{equation}
We compute the prior once per layer and reuse it across both
classifier-free guidance (CFG) branches. TRELLIS.2 uses $\lambda=0.5$ and
$B'=\min(N,3B)$. Wan and MiniMax-H3 use $\lambda=0$.

\paragraph{Selection and reuse.}
At each refresh, we store the selected indices $S_g$ and the remaining
count $r_{gc}=n_c-|S_g\cap\mathcal C_c|$ for each cell. We reuse both
until the next refresh. Each executed attention call fits paired nodes to
the current K/V and evaluates them in a joint softmax with the exact keys.
Each node represents $r_{gc}/2$ tokens. MiniMax-H3 selects only video keys;
text and audio prefix keys are always retained exactly. Both scoring stages
include all prefix keys in the log-normalizer $\widehat\ell_i$.

On fixed activations from the TRELLIS.2 ablation subset at 15\% exact density,
the $3B$ candidates covered 95.46\% of the attention mass of the dense
group-level top-$B$ set. After refinement, the $B$ selected keys carried
82.08\% of the total dense attention mass.

\paragraph{Selection on the crown.}
Figure~\ref{fig:sup-spatial-selection} shows the query group one quarter
of the way through the Hilbert order (dense shape-1024, seed~42, step~1,
layer~15, head~1). At $B=1{,}992$ of 13,278 keys, the $3B=5{,}976$ coarse
candidates cover 95.25\% of the dense attention mass. Taking the top-$B$
coarse keys directly covers only 81.87\%; refining the candidates raises
the selected keys' share to 87.63\%.

\section{Joint K--V moment matching}
\label{sec:sup-moments}

For cell $c$, let $u=u_c$ denote our estimate of the direction of
greatest key variation. Write $\E$ for the cell average,
$\delta k=k-\bar k$ and $\delta v=v-\bar v$. Define
\begin{equation}
 \Sigma^{kk}=\E[\delta k\,\delta k^\top],\qquad
 \Sigma^{vk}=\E[\delta v\,\delta k^\top].
\end{equation}
For projected variance $\sigma^2=u^\top\Sigma^{kk}u>0$, the weight
$w=u^\top\delta k/\sigma$ has zero mean and unit second moment. Applying
the same weights to the key and value deviations gives
\begin{equation}
\begin{aligned}
 k^\Delta&=\E[\delta k\,w]=\Sigma^{kk}u/\sigma,\\
 v^\Delta&=\E[\delta v\,w]=\Sigma^{vk}u/\sigma,\\
 u^\top k^\Delta&=u^\top\Sigma^{kk}u/\sigma=\sigma .
\end{aligned}
\label{eq:sup-offsets}
\end{equation}
The equally weighted nodes $(\bar k+k^\Delta,\bar v+v^\Delta)$ and
$(\bar k-k^\Delta,\bar v-v^\Delta)$ preserve both means by symmetry.
Their key covariance is $k^\Delta(k^\Delta)^\top$ and their value--key
covariance is $v^\Delta(k^\Delta)^\top$. Hence
\begin{equation}
\begin{aligned}
 u^\top k^\Delta(k^\Delta)^\top u&=\sigma^2,\\
 v^\Delta(k^\Delta)^\top u&=\sigma v^\Delta=\Sigma^{vk}u .
\end{aligned}
\label{eq:sup-projected}
\end{equation}
These identities hold for any estimated unit direction. If the projected
variance is zero, both nodes equal the cell means.

On TRELLIS.2, training-free \method{} estimates $u_c$ separately for each
layer, head and CFG branch. At the first denoising step, it takes three
power iterations from a fixed vector. At each later step, it takes one
iteration from the previous step's $u_c$ using the current keys.

\paragraph{Query-dependent value response.}
Let $f(q)=\E[e^{q^\top k}v]/\E[e^{q^\top k}]$ denote the exact normalized
cell response. At $q=0$, $f(0)=\bar v$. Differentiating the quotient gives
$J_f(0)=\E[vk^\top]-\bar v\bar k^\top=\Sigma^{vk}$.
For the two nodes the common factor $e^{q^\top\bar k}$ cancels, giving
\begin{equation}
 \widehat f(q)=\bar v+v^\Delta\tanh(q^\top k^\Delta).
\end{equation}
Its Jacobian at zero is $v^\Delta(k^\Delta)^\top$.
Eq.~\eqref{eq:sup-projected} then gives
\begin{equation}
 \left.\frac{d}{d\alpha}\widehat f(\alpha u)\right|_{\alpha=0}
 =\Sigma^{vk}u
 =\left.\frac{d}{d\alpha}f(\alpha u)\right|_{\alpha=0}.
\end{equation}
A mean tail returns $\bar v$ for every query.

\begin{figure}[tb]
\centering
\includegraphics[width=\linewidth]{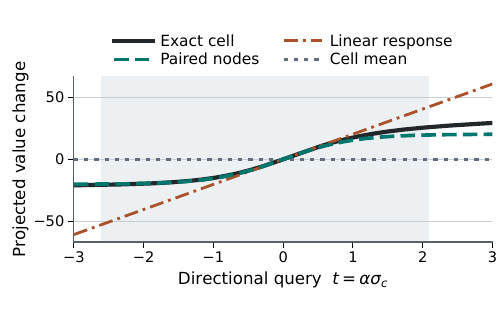}
\caption{\textbf{Directional response of the circled cell in
Fig.~\ref{fig:sup-spatial-selection}.} For $q=\alpha u$, we project the
change $f(q)-\bar v$ onto $v^\Delta/\|v^\Delta\|$. The shaded interval
spans the 5th to 95th percentiles of $\sigma_c u^\top q_i$ over the actual
queries in this head.}
\label{fig:sup-cell-response}
\end{figure}

\begin{table*}[t]
\centering
\caption{\textbf{Power iterations, cell size and query group size on TRELLIS.2.}
(a) All variants share the selected keys. Power iteration starts from a fixed
vector at denoising step~1. We compute exact $u_c$ by eigendecomposition
at each step. Projected variance is relative to its exact maximum, weighted
by cell size. Both RMSEs compare attention outputs. (b) uses the setting in bold.}
\label{tab:sup-sensitivity}
\footnotesize
\setlength{\tabcolsep}{2pt}
\begin{tabular*}{\textwidth}{@{\extracolsep{\fill}}cclrrrr@{\hspace{1.2em}}crrr@{}}
\toprule
\multicolumn{7}{c}{(a) Power iterations for $u_c$ with $4^3$ cells and 128 queries per group} &
\multicolumn{4}{c}{(b) Cell and query group size}\\
\cmidrule(r){1-7}\cmidrule(l){8-11}
\shortstack{Iterations\\at step 1} & \shortstack{Iterations\\at steps 2--3} &
\shortstack[l]{Starting vector\\at steps 2--3} & \shortstack[r]{Projected\\variance (\%)} &
\shortstack[r]{RMSE vs.\\dense (\%)} & \shortstack[r]{RMSE vs.\\exact $u_c$ (\%)} &
\shortstack[r]{Node fit\\(ms)} & Cell & Group & \shortstack[r]{RMSE vs.\\dense (\%)} &
\shortstack[r]{Attention\\(ms)}\\
\midrule
1 & 1 & Fixed vector & 71.3 & 4.338 & 1.102 & 0.80 & $2^3$ & 128 & 2.358 & 13.36\\
3 & 3 & Fixed vector & 92.5 & 4.248 & 0.645 & 1.07 & $8^3$ & 128 & 5.777 & 6.70\\
5 & 5 & Fixed vector & 96.8 & 4.233 & 0.467 & 1.35 & $4^3$ & 64  & 3.727 & 6.67\\
\multicolumn{2}{c}{Exact $u_c$} & --- & 100.0 & 4.228 & 0.000 & 1{,}486.95 & $4^3$ & 256 & 4.866 & 8.97\\
\midrule
\textbf{3} & \textbf{1} & \textbf{Previous step's direction} & 94.7 & 4.243 & 0.561 & 0.90 & $4^3$ & \textbf{128} & 4.243 & 5.95\\
\bottomrule
\end{tabular*}
\end{table*}

\paragraph{Response on the crown.}
Of the cells with at least two tokens in Fig.~\ref{fig:sup-spatial-selection},
the circled cell has the most dense attention mass on unselected keys
(51 of 53 tokens). Figure~\ref{fig:sup-cell-response} uses all 53 keys and
values. At $\alpha=0$, the dense and paired responses have the same slope
(139.07). At $\alpha\sigma_c=-1.5$ and $+1.5$, the dense response changes
by $-18.15$ and $+22.36$. The paired nodes give $-18.29$ and $+18.29$,
and the linear approximation gives $-30.31$ and $+30.31$.

\paragraph{Ablation on TRELLIS.2.}
Table~\ref{tab:sup-sensitivity} uses fixed Q/K/V from layer~15 at denoising
steps 1--3 on the TRELLIS.2 ablation subset (positive CFG branch,
scale 7.5, 15\% exact KV). We measure relative attention RMSE on the same
512 queries and all 12 heads per input, then average over steps and objects.
H20 timings cover all tokens. Attention time averages one selection refresh
and two reuses with geometry and the low-resolution prior precomputed.

Three iterations capture 92.5\% of the maximum projected key variance at
step~1. Starting from the previous step's direction and taking one
iteration at later steps brings the default setting to 94.7\%, as reported
in Table~\ref{tab:sup-sensitivity}. The default gives 4.243\% attention
RMSE, compared with 4.228\% for exact $u_c$. With $4^3$ cells, groups of
128 are fastest.
At that group size, $2^3$ cells lower RMSE to 2.358\% at $2.25\times$
the attention time.

\section{Excluding selected tokens from tail statistics}
\label{sec:sup-tail}

For each cell and query group, let $R=\mathcal C_c\cap S_g$ be the $s$
selected tokens and $T=\mathcal C_c\setminus S_g$ the $r$ remaining
tokens, with $n=s+r$. \method{} fits one pair of nodes to the full cell
and shares it across query groups. With \emph{selected-token exclusion},
each group fits its own pair to $T$ along the same $u_c$. Both variants
use the selected tokens exactly and assign $r/2$ tokens to each node.

\paragraph{Tail approximation error.}
Fix a query $q$ and take $\phi(k,v)=e^{q^\top k}$ for the denominator or
$\phi(k,v)=e^{q^\top k}v$ for the numerator. Write $\E_C,\E_R,\E_T$ for
uniform averages over the full cell, its selected tokens and its remaining
tokens, respectively, and $\E_\pm$ for the average over the two nodes.
For $r,s>0$, the identity $n\E_C=s\E_R+r\E_T$ gives
\begin{equation}
\begin{aligned}
 r\E_\pm[\phi]-r\E_T[\phi]
 ={}&r\big(\E_\pm[\phi]-\E_C[\phi]\big)\\
 &+\frac{rs}{n}\big(\E_R[\phi]-\E_T[\phi]\big).
\end{aligned}
\label{eq:sup-tail-error}
\end{equation}
The first term is the error from representing the cell by two nodes.
The second depends on how the selected and remaining tokens differ.
At $q=0$, the exact and approximate tail weights both equal $r$, and
their weighted value sums differ by $r(\bar v_C-\bar v_T)$.

Let $N_i,D_i$ be the dense numerator and denominator for one query, with
$o_i=N_i/D_i$. If the two approximations change these sums by
$\Delta N_i,\Delta D_i$, the complete output changes by
\begin{equation}
 \widehat o_i-o_i=
 \frac{\Delta N_i-o_i\Delta D_i}{D_i+\Delta D_i}.
\label{eq:sup-output-error}
\end{equation}
Numerator and denominator errors can reinforce or cancel. With $C$
occupied cells and head dimension $d$, fitting shared nodes takes
$O(Nd)$ work for a fixed number of power iterations and $O(Cd)$ node
storage per head. Separate pairs for $G$ groups can take $O(GCd)$ storage.

\begin{table}[t]
\centering
\caption{Effect of selected-token exclusion on TRELLIS.2.
Denoising time and speedup are measured on the TRELLIS.2 ablation subset,
whose dense shape-1024 reference takes 17.66\,s on one H20; this differs
from the full 50-object evaluation pool behind Table~1 of the main paper.
Attention RMSE uses fixed inputs from the same ablation subset.}
\label{tab:sup-tail-fit}
\small
\setlength{\tabcolsep}{2pt}
\begin{tabular*}{\columnwidth}{@{\extracolsep{\fill}}lrrr@{}}
\toprule
Tail statistics & \shortstack[r]{Denoising\\time (s)$\downarrow$}
    & Speedup$\uparrow$ & \shortstack[r]{Attention\\RMSE (\%)$\downarrow$}\\
\midrule
Full cell (shared) & 14.17 & $1.25\times$ & 3.606\\
Fit unselected tokens & 32.43 & $0.54\times$ & 3.769\\
\bottomrule
\end{tabular*}
\end{table}

We share one node pair per cell because, at 15\% exact KV, fitting each
group's unselected tokens separately reduces speedup over Dense from
$1.25\times$ to $0.54\times$ while changing attention RMSE by only
0.163 percentage points (Table~\ref{tab:sup-tail-fit}).

\raggedbottom
\section{Generation and evaluation settings}
\label{sec:sup-settings}

\begin{table*}[t]
\centering
\caption{Settings for the main 3D and video comparisons. Cell extents use
$(x,y,z)$ for TRELLIS.2 and $(t,h,w)$ for video. $N$ counts the tokens
eligible for selection. Sol's $\tau$ is a selection threshold.}
\label{tab:sup-settings}
\small
\setlength{\tabcolsep}{4pt}
\begin{tabular*}{\textwidth}{@{\extracolsep{\fill}}lccc@{}}
\toprule
 & TRELLIS.2 & Wan2.1-1.3B & MiniMax-H3\\
\midrule
Output setting & Shape resolution 1024 & $480\times832$, 81 frames & $768\times1344$, 345 frames\\
Denoising workload & 12 steps, 21 model calls & 50 steps, 100 model calls & 50 joint-model calls\\
Generation GPUs & 1 H20 & 1 H20 & 7 H20s\\
\method{} query group size & 128 & 128 & 128\\
\method{} KV cell size & $4\times4\times4$ & $2\times4\times8$ & $1\times8\times8$\\
\method{} exact KV budget & 10\% or 15\% & 20\% & 20\% of video KV\\
\method{} candidate budget & $\min(N,3B)$ & 60\% & 60\% of video KV\\
\method{} selection refresh & Steps 1, 4, 7, 10 & Steps 10, 26 & Calls 10, 26\\
MC-Sparse token budget & 15\% & 25\% & 25\% of video KV\\
PISA block budget & 40\% & 40\% & 40\% of eligible video blocks\\
Sol-Attn threshold $\tau$ & 0.52 & 0.26 & 0.13\\
\bottomrule
\end{tabular*}
\end{table*}

\paragraph{Denoising settings.}
Table~\ref{tab:sup-settings} details Tables~1 and~2 of the main paper.
TRELLIS.2 shares the dense upstream stages and uses CFG~7.5 in the
shape-1024 denoiser. Wan uses UniPC with CFG~5. MiniMax-H3 jointly
generates audio and 24-fps video. All three keep the first transformer
layer dense, group queries in Hilbert order and form KV cells from token
coordinates. Wan places the first latent frame in its own temporal bin.

\paragraph{Exact KV counts.}
Across the evaluated TRELLIS.2 objects in the main comparison, the
high-resolution sequences have 8,708--37,148 occupied tokens. This yields
871--3,715 exact keys per group at 10\% density and 1,306--5,572 at 15\%.
On both video models, \method{} operates under a stricter 20\% exact video-KV
budget compared with the 25\% budget used by MC-Sparse.
Wan retains 6,552 of 32,760 video keys after refining $3B=19{,}656$ candidates,
whereas the native 25\% MC-Sparse budget rounds to 8,192 keys.

MiniMax-H3 has 102,816 video tokens. \method{} selects 20,563 exact video
keys (20\%) after $3B$ candidate retrieval and includes all 1,261--1,285
text/audio prefix keys. Every executed attention operator evaluates text/audio
queries densely over all keys. Every video query includes the entire exact
prefix in its joint softmax, and all approximate tail terms use video KV only.
MC-Sparse's 128-token tile rounding at 25\% budget yields 26,880 or 27,008
total exact keys, including 25,605--25,724 video keys. Sol and PISA force 20
or 21 prefix blocks of width 64 into the exact set. The boundary block adds
5--60 exact video tokens. PISA selects another 642 video blocks and masks
padding in the final block. Sol selects further video blocks using $\tau$.

\paragraph{Budget choice and denoising latency.}
On the video models, thanks to token refinement and paired-node tail
compensation, \method{} needs only a 20\% exact video-KV budget to
substantially outperform MC-Sparse at 25\%, while achieving lower
end-to-end latency with fewer exact video keys (Table~2 of the main paper).

\paragraph{Fidelity and aggregation.}
Each dense reference shares the input and seed of its sparse counterpart.
Following Sec.~4.1 of the main paper, the main 3D comparison evaluates the 50
collected images on TRELLIS.2, and the main video comparisons evaluate the 50
randomly sampled VBench-enhanced prompts on Wan2.1-1.3B and MiniMax-H3. For
efficiency, component ablations (Sec.~4.3 of the main paper and
Secs.~\ref{sec:sup-tail}--\ref{sec:sup-wan-ablation}) use a random subset of
20 inputs from the corresponding evaluation pool under the same fixed seed.

We draw 300,000 area-weighted points on each mesh and measure distances to
the opposite mesh surface in both directions. CD is the sum of the two
directional means. HD95 is the larger directional 95th percentile. We
multiply both by 1,000 for reporting. Surface F1 uses a distance threshold
of 0.005, and volumetric IoU uses a $256^3$ occupancy grid. Both are
reported as percentages. For video, we evaluate every decoded RGB frame.
PSNR uses the mean squared error over the complete clip with RGB in
$[0,1]$. We average framewise SSIM and AlexNet LPIPS within each clip,
then give each clip equal weight.

\paragraph{Generation seed.}
All compared variants, including their dense references, use one fixed
generation seed, 42. The seed is fixed in advance and shared by every
method, so for a given input all variants see identical initial noise,
image features and coordinates, and each dense reference exactly matches
its sparse counterpart. Component ablations use the same seed on their
20-input subset. Timing repetitions are independent of the generation
seed and are described below.

\paragraph{Timing.}
Wall time covers the shape-1024 denoiser or all video denoising calls,
including routing, optional prior construction, moment estimation and
transfers. Loading, text encoding and decoding occur outside the interval.
TRELLIS.2 averages three timed runs after one warmup. H3 reports the maximum
wall time across seven ranks, including communication. Speedup divides mean
paired dense time by mean method time.

\paragraph{Block caching and parallel scaling (Table~5, Sec.~4.5 of the main paper).}
To fit the unsharded single-GPU baseline within a single H20's memory for
direct 1-GPU to 8-GPU scaling comparisons, MiniMax-H3 is evaluated at
$480\times832$ (124 frames), while Wan2.1-1.3B uses $480\times832$ (81 frames)
and TRELLIS.2 uses shape resolution 1024. TRELLIS.2 caches each block's
residual, recomputing at steps 1/4/7/10 on the positive CFG branch and 1/4/7
on the negative branch. Both video models recompute the full stack at steps
1--10 and every third step from 11 through 50, for 24 scheduled evaluations.
Wan adds steps 21 and 31 for KV refreshes (26 evaluations per CFG branch).
H3 reuses the entire residual, including its text and audio components.
The eight-GPU rows distribute each sample across all eight GPUs and report
speedup over single-GPU dense denoising.

\section{Component ablations on Wan2.1}
\label{sec:sup-wan-ablation}

On the Wan2.1 ablation subset of VBench-enhanced prompts, refining $3B$
candidates raises PSNR from 28.188 to 31.992\,dB at $B=6{,}552$.
With refinement fixed, paired K--V nodes reduce LPIPS from 0.0233 to
0.0203 relative to the mean tail (Table~\ref{tab:sup-wan-components}).

\smallskip\noindent\begin{minipage}{\columnwidth}
\centering
\captionsetup{hypcap=false}
\captionof{table}{Component ablations on Wan2.1-1.3B. Scores compare all
81 frames with same-seed dense generation under the settings in
Table~\ref{tab:sup-settings}.}
\label{tab:sup-wan-components}
\footnotesize
\setlength{\tabcolsep}{1.7pt}
\begin{tabular*}{\columnwidth}{@{\extracolsep{\fill}}lrrr@{}}
\toprule
Variant & PSNR (dB)$\uparrow$ & SSIM$\uparrow$ & LPIPS$\downarrow$\\
\midrule
w/o token refinement & 28.188 & 0.9243 & 0.0467\\
Mean tail & 31.378 & 0.9599 & 0.0233\\
\midrule
\textbf{TES-Attn} & 31.992 & 0.9626 & 0.0203\\
\bottomrule
\end{tabular*}
\end{minipage}

\twocolumn[{%
\noindent\begin{minipage}{\linewidth}
\centering
\captionsetup{hypcap=false}
\includegraphics[width=\linewidth]{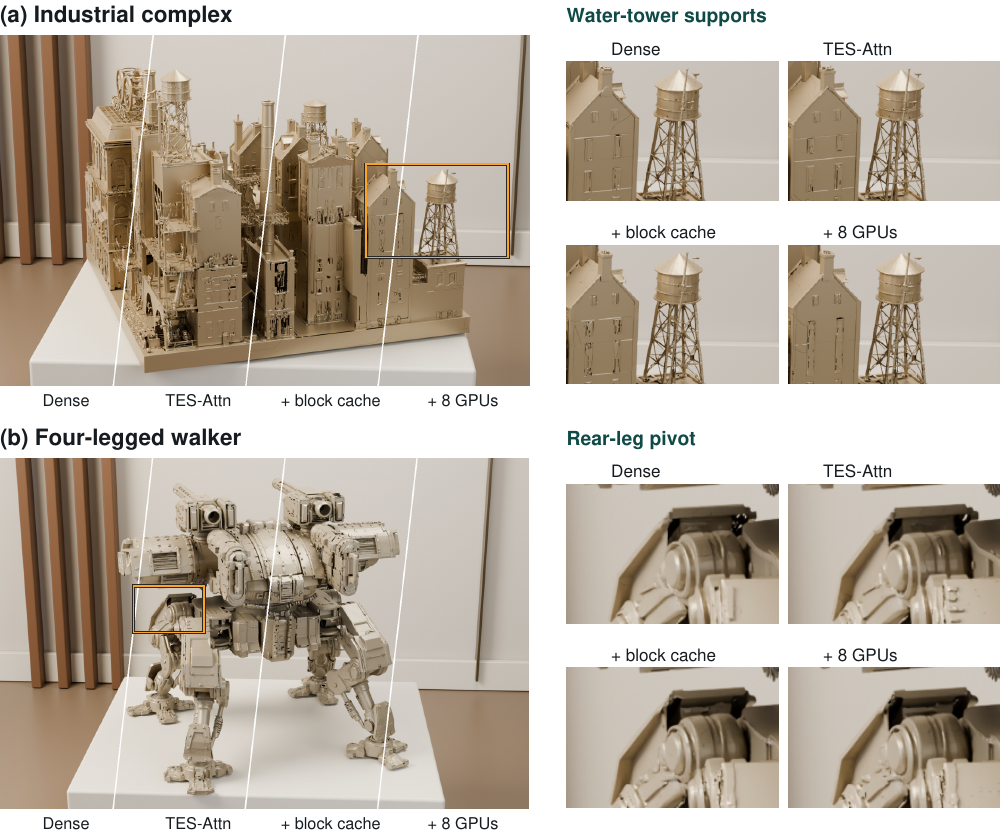}
\captionof{figure}{\textbf{From dense generation to eight-GPU inference on TRELLIS.2.}
Each render shows, from left to right, Dense, TES-Attn, TES-Attn with block
caching, and the cached model on eight GPUs. The insets compare the tower supports in (a) and the walker's rear-leg pivot in (b), using the same crop, camera, and lighting across stages.}
\label{fig:sup-accel-3d}
\end{minipage}

\bigskip
\noindent\begin{minipage}{\linewidth}
\centering
\captionsetup{hypcap=false}
\captionof{table}{\textbf{Per-case denoising time and mesh fidelity at each stage.}
Speedup is relative to single-GPU Dense on the same object.
CD and HD95 are scaled by $10^3$. F1 at distance 0.005 and volumetric IoU are percentages.}
\label{tab:sup-accel-3d}
\footnotesize
\setlength{\tabcolsep}{1.5pt}
\begin{tabular*}{\linewidth}{@{\extracolsep{\fill}}lrrrrrrrrrrrr@{}}
\toprule
& \multicolumn{6}{c}{Industrial complex} & \multicolumn{6}{c}{Four-legged walker}\\
\cmidrule(lr){2-7}\cmidrule(l){8-13}
Stage & Time (s) & Speedup & CD & HD95 & F1 & IoU
      & Time (s) & Speedup & CD & HD95 & F1 & IoU\\
\midrule
Dense         & 74.52 & $1.00\times$ & 0.000 & 0.000 & 100.00 & 100.00 & 39.12 & $1.00\times$ & 0.000 & 0.000 & 100.00 & 100.00\\
TES-Attn      & 50.54 & $1.47\times$ & 0.970 & 1.965 & 99.34 & 74.86 & 28.49 & $1.37\times$ & 0.966 & 1.910 & 99.34 & 82.37\\
+ block cache & 22.48 & $3.32\times$ & 1.536 & 2.921 & 98.68 & 68.66 & 11.63 & $3.36\times$ & 1.659 & 2.980 & 98.36 & 81.18\\
+ 8 GPUs      &  5.57 & $13.38\times$ & 1.536 & 2.921 & 98.68 & 68.66 & 2.74 & $14.29\times$ & 1.659 & 2.980 & 98.36 & 81.18\\
\bottomrule
\end{tabular*}
\end{minipage}\par\smallskip
}]

\section{3D generation under cumulative acceleration}
\label{sec:sup-accel-3d}

Figure~\ref{fig:sup-accel-3d} and Table~\ref{tab:sup-accel-3d} report per-case results as we cumulatively add sparse attention, block caching, and eight-GPU parallelism on TRELLIS.2. On the four-legged walker, denoising falls from 39.12\,s to 2.74\,s ($14.29\times$). The circular rear-leg pivot and its angled guard retain their shape across all four stages, with 98.36\% surface F1 over the full mesh. On the industrial complex, the water tower retains its lattice supports at $13.38\times$ speedup and 98.68\% surface F1.

\twocolumn[{%
\noindent\begin{minipage}{\linewidth}
\centering
\captionsetup{hypcap=false}
\includegraphics[width=.94\linewidth]{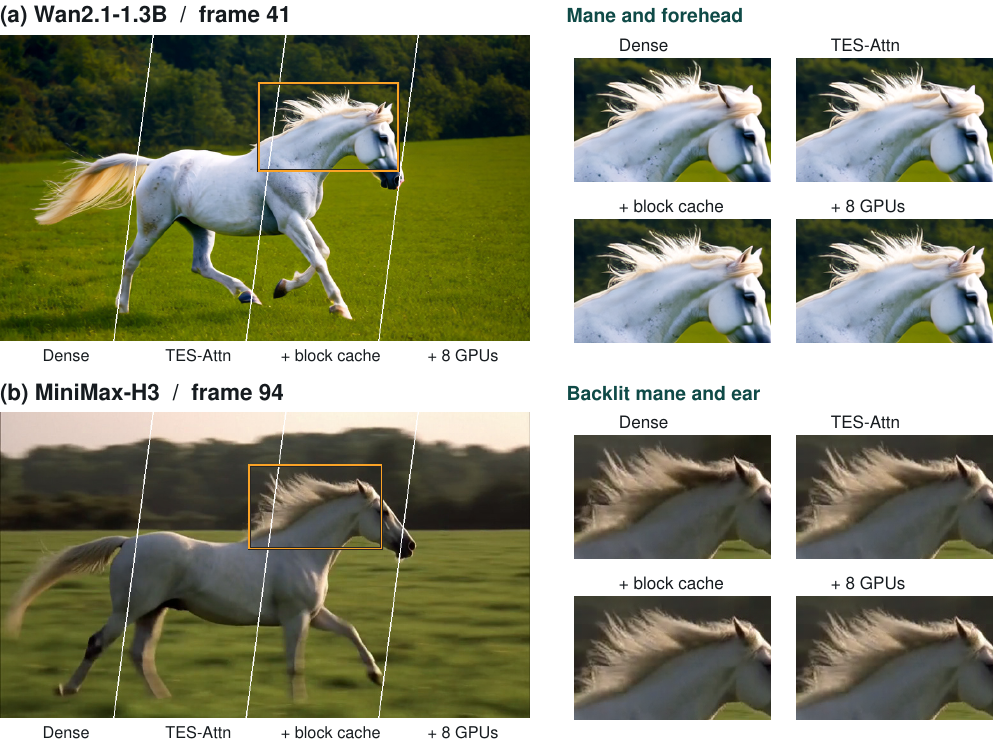}
\captionof{figure}{\textbf{Four stages of accelerated video generation.}
The strips compare the same frame across all four stages. Insets show
individual mane hairs on Wan and the backlit ear on MiniMax-H3.
See \texttt{wan\_acceleration.mp4} and \texttt{h3\_acceleration.mp4}
for the full clips.}
\label{fig:sup-accel-video}
\end{minipage}

\bigskip
\noindent\begin{minipage}{\linewidth}
\centering
\captionsetup{hypcap=false}
\captionof{table}{\textbf{Denoising time and full-clip fidelity at each stage.}
The full-clip fidelity columns complement the denoising-speed results of
Table~5 in the main paper. Quality is measured over every $480\times832$
RGB frame against the same-seed dense reference. Speedup uses the
single-GPU dense time for each model.}
\label{tab:sup-accel-video}
\small
\setlength{\tabcolsep}{1.5pt}
\begin{tabular*}{\linewidth}{@{\extracolsep{\fill}}lrrrrrrrrrr@{}}
\toprule
& \multicolumn{5}{c}{Wan2.1-1.3B (81 frames)} & \multicolumn{5}{c}{MiniMax-H3 (124 frames)}\\
\cmidrule(lr){2-6}\cmidrule(l){7-11}
Stage & Time (s) & Speedup & PSNR & SSIM & LPIPS
      & Time (s) & Speedup & PSNR & SSIM & LPIPS\\
\midrule
Dense         & 234.86 & $1.00\times$  & $\infty$ & 1.0000 & 0.0000 & 367.17 & $1.00\times$  & $\infty$ & 1.0000 & 0.0000\\
TES-Attn      & 161.45 & $1.45\times$  & 31.82 & 0.9410 & 0.0433 & 320.36 & $1.15\times$  & 25.74 & 0.8979 & 0.0932\\
+ block cache &  95.78 & $2.45\times$  & 29.65 & 0.9178 & 0.0720 & 164.06 & $2.24\times$  & 24.58 & 0.8790 & 0.1195\\
+ 8 GPUs      &  13.18 & $17.82\times$ & 29.65 & 0.9178 & 0.0720 &  23.85 & $15.39\times$ & 24.58 & 0.8790 & 0.1195\\
\bottomrule
\end{tabular*}
\end{minipage}\par\smallskip
}]

\section{Video generation under cumulative acceleration}
\label{sec:sup-accel-video}

Table~\ref{tab:sup-accel-video} complements Table~5 of the main paper by
reporting full-clip fidelity alongside denoising time at each of the four
acceleration stages, and Figure~\ref{fig:sup-accel-video} shows matched
frames from the same generations. On Wan2.1-1.3B, eight-GPU inference
takes 13.18\,s ($17.82\times$ speedup) with 29.65\,dB PSNR and 0.0720
LPIPS. On MiniMax-H3, it takes 23.85\,s ($15.39\times$) with 24.58\,dB
PSNR and 0.1195 LPIPS.

Adding block caching to TES-Attn lowers full-clip PSNR by 2.17\,dB on Wan
and 1.16\,dB on H3. Moving the cached model from one GPU to eight brings
a further $7.27\times$ and $6.88\times$ speedup, respectively. Every
decoded RGB frame is pixel-identical to its single-GPU cached counterpart
for both models.

\twocolumn[{%
\noindent\begin{minipage}{\linewidth}
\centering
\captionsetup{hypcap=false}
\includegraphics[width=\linewidth]{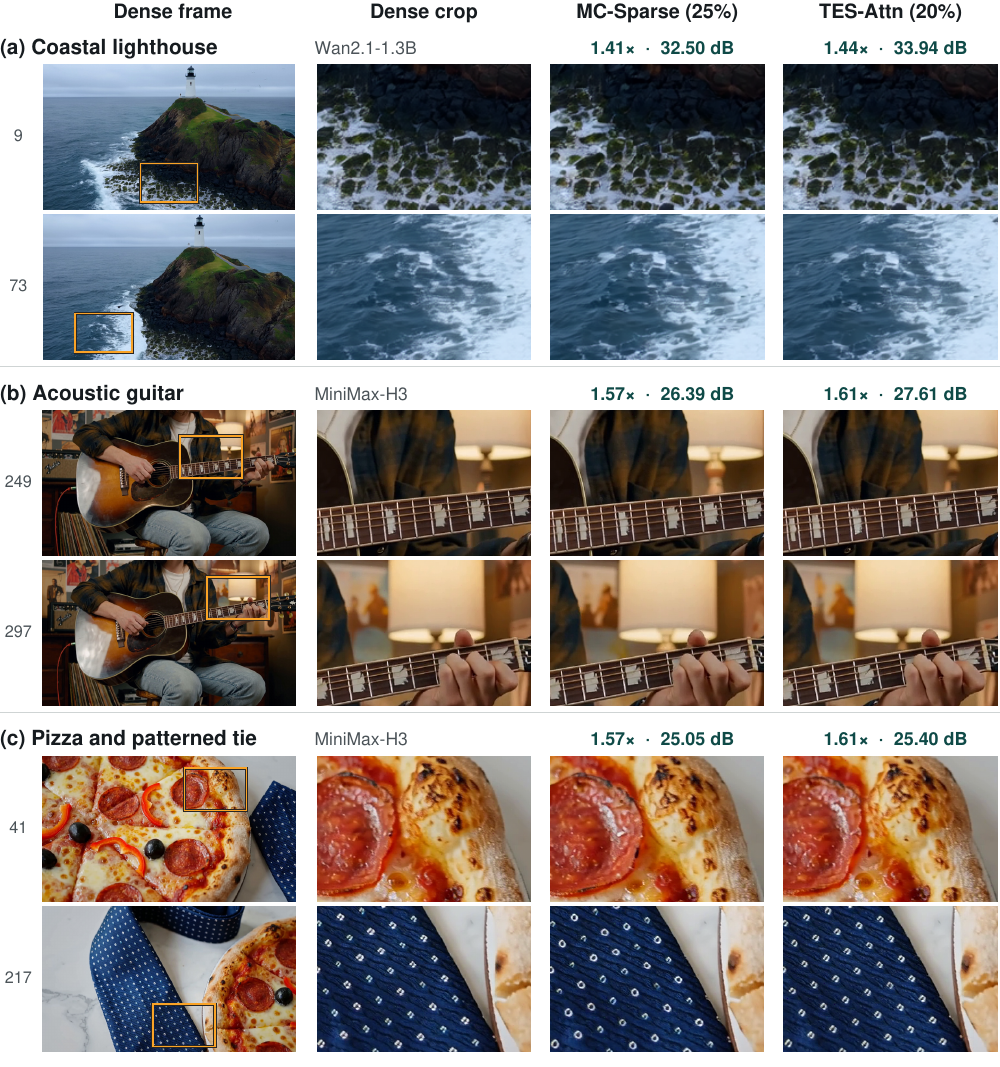}
\captionof{figure}{\textbf{Video details at two frames per clip.}
Each crop shows the region marked on the dense frame. Labels give the
nominal video KV budget, denoising speedup and full-clip PSNR. Dense
uses the same hardware as each sparse method. Wan generates 81 frames at
$480\times832$ on one H20, and MiniMax-H3 generates 345 frames at
$768\times1344$ on seven H20s.}
\label{fig:sup-sparse-video-detail}
\end{minipage}\par\smallskip
}]

\section{Video detail under sparse attention}
\label{sec:sup-sparse-video-detail}

As the guitarist changes fingering, TES-Attn preserves the spacing of the
white fret markers (Fig.~\ref{fig:sup-sparse-video-detail}).
It reaches $1.61\times$ speedup and 27.61\,dB on this clip, a 1.22\,dB
gain over MC-Sparse. On the rocky coast, where the moving surf breaks
into thin lines of foam, TES-Attn reaches 33.94\,dB and reduces LPIPS
from 0.0319 to 0.0254.

\twocolumn[{%
\noindent\begin{minipage}{\linewidth}
\centering
\captionsetup{hypcap=false}
\includegraphics[width=.94\linewidth]{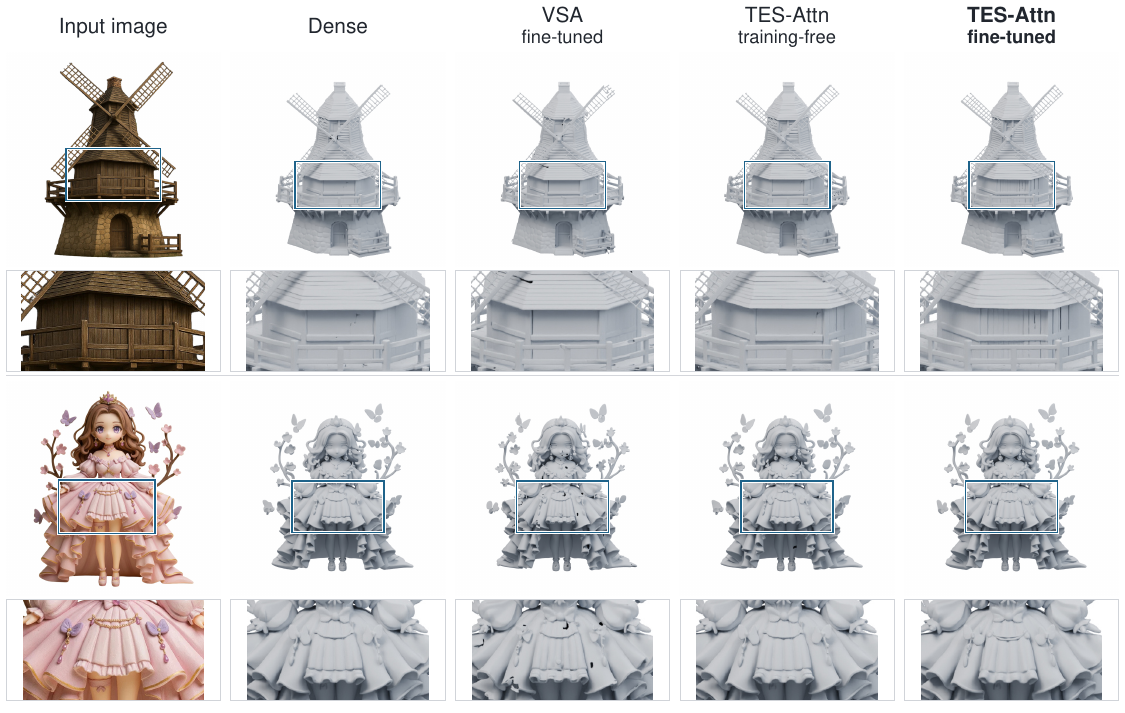}
\captionof{figure}{\textbf{Matched TRELLIS.2 generations at 12.5\% KV.} On the windmill, the fine-tuned mesh resolves the vertical planks behind the balcony railing. On the butterfly princess, the detail views show the pleats and hanging ornaments at the front of the skirt. Each row shares a camera and detail crop across all four meshes.}
\label{fig:sup-trainability}
\end{minipage}\par\smallskip
}]

\section{Compatibility with supervised fine-tuning}
\label{sec:sup-trainability}

While \method{} is designed as a training-free framework, its paired KV representation is differentiable and directly compatible with supervised fine-tuning (SFT) to support higher sparsity (Sec.~5 of the main paper). To verify this compatibility, we fine-tune \method{} and VSA on Foundation3D for 4,000 flow-matching updates.
\method{} learns lightweight rank-16 gates (1.53M parameters) that adjust the combined
attention mass of each cell's paired nodes and scale their value offsets.
At each denoising step, the
fine-tuned model estimates $u_c$ with three power iterations from a fixed
vector. VSA learns gated pooling over Morton blocks. The batch size and
learning rate are 16 and $10^{-5}$ for \method{}, and 32 and $10^{-6}$ for VSA.

All evaluations use TRELLIS.2 at shape resolution 1024 and CFG 7.5, with
the same image features, coordinates and initial noise across methods.
Because fine-tuning shifts the model's latent distribution away from the
original model, metrics defined against the dense output of that original
model, such as CD, HD95, F1 and IoU, no longer provide a meaningful
reference. We therefore measure input alignment instead. DINO-I measures
input-to-render cosine similarity over four views with DINOv2-L/14.
Uni3D-G measures image-to-shape similarity using three samples of
8,192 gray surface points each.

\medskip
\noindent\begin{minipage}{\linewidth}
\centering
\captionsetup{hypcap=false}
\captionof{table}{\textbf{Input alignment and denoising time on TRELLIS.2.}
KV gives the fraction of tokens retained by TES-Attn or 64-token blocks
retained by VSA. Time averages three 12-step runs (21 model calls) after
warmup on one H20.}
\label{tab:sup-trainability}
\footnotesize
\setlength{\tabcolsep}{3pt}
\begin{tabular*}{\linewidth}{@{\extracolsep{\fill}}lrrrr@{}}
\toprule
Method & KV & DINO-I$\uparrow$ & Uni3D$\uparrow$ & Time (s)$\downarrow$\\
\midrule
Dense & 100\% & 0.7267 & 0.3516 & 17.91\\
VSA (fine-tuned) & 12.5\% & 0.7281 & 0.3454 & \textbf{13.66}\\
TES-Attn (training-free) & 12.5\% & 0.7277 & 0.3494 & 14.41\\
\midrule
TES-Attn (fine-tuned) & 12.5\% & \textbf{0.7489} & 0.3540 & 15.23\\
TES-Attn (fine-tuned) & 7.5\% & 0.7360 & \textbf{0.3581} & 14.34\\
\bottomrule
\end{tabular*}
\end{minipage}

\medskip
\noindent At 12.5\% KV, fine-tuning raises mean DINO-I from 0.7277 to
0.7489 and mean Uni3D from 0.3494 to 0.3540. Lowering the budget to
7.5\% KV still gives 0.3581 Uni3D in 14.34\,s, showing that the paired
KV representation remains compatible with supervised fine-tuning at
higher sparsity.

\end{document}